\documentclass[conference]{IEEEtran}
\IEEEoverridecommandlockouts
\usepackage{cite}
\usepackage{amsmath,amssymb,amsfonts}
\usepackage{algorithmic}
\usepackage{graphicx}
\usepackage{textcomp}
\usepackage{xcolor}
\usepackage{multirow}

\usepackage{comment}
\usepackage{tabularx}
\usepackage{makecell}
\usepackage[table]{xcolor}
\usepackage{multirow}
\usepackage{array}
\usepackage[hidelinks]{hyperref}
\usepackage{booktabs}
\usepackage{amsmath}
\usepackage{amssymb}
\usepackage{caption}
\usepackage{jabbrv}

\def\BibTeX{{\rm B\kern-.05em{\sc i\kern-.025em b}\kern-.08em
    T\kern-.1667em\lower.7ex\hbox{E}\kern-.125emX}}
\begin{document}
\bstctlcite{citation_control}

\title{Recovering Intention \\from Distorted Speech in Patients Using EEG
% 
% {\footnotesize \textsuperscript{*}Note: Sub-titles are not captured for https://ieeexplore.ieee.org  and
% should not be used}
\thanks{This work was partly supported by the Institute of Information \& Communications Technology Planning \& Evaluation (IITP) grant funded by the Korea government (MSIT) (No. RS-2019-II190079, Artificial Intelligence Graduate School Program (Korea University)) and the National Research Foundation of Korea (NRF) grant funded by the Korea government (MSIT) (No. RS-2026-25608054, Development of Agentic Brain-To-Speech Technology Based on a Neural Foundation Model).}
}

\author{

\IEEEauthorblockN{Ha-Na Jo}
\IEEEauthorblockA{\textit{Dept. of Artificial Intelligence} \\
\textit{Korea University} \\
Seoul, Republic of Korea \\ 
hn\_jo@korea.ac.kr} \\

% \and

\IEEEauthorblockN{Jung-Sun Lee}
\IEEEauthorblockA{\textit{Dept. of Artificial Intelligence} \\
\textit{Korea University} \\
Seoul, Republic of Korea \\ 
jungsun\_lee@korea.ac.kr}

\and

\IEEEauthorblockN{Eunyeong Ko}
\IEEEauthorblockA{\textit{Dept. of Artificial Intelligence} \\
\textit{Korea University} \\
Seoul, Republic of Korea \\
eunyeong\_ko@korea.ac.kr} \\

% \and

\IEEEauthorblockN{Seong-Whan Lee}
\IEEEauthorblockA{\textit{Dept. of Artificial Intelligence} \\
\textit{Korea University} \\
Seoul, Republic of Korea \\
sw.lee@korea.ac.kr}

% \IEEEauthorblockN{Anonymous}
% \IEEEauthorblockA{\textit{Anonymous} \\
% \textit{Anonymous} \\
% Anonymous \\ 
% Anonymous@email} \\

% % \and

% \IEEEauthorblockN{Anonymous}
% \IEEEauthorblockA{\textit{Anonymous} \\
% \textit{Anonymous} \\
% Anonymous \\ 
% Anonymous@email} 

% \and

% \IEEEauthorblockN{Anonymous}
% \IEEEauthorblockA{\textit{Anonymous} \\
% \textit{Anonymous} \\
% Anonymous \\ 
% Anonymous@email} \\

% % \and

% \IEEEauthorblockN{Anonymous}
% \IEEEauthorblockA{\textit{Anonymous} \\
% \textit{Anonymous} \\
% Anonymous \\ 
% Anonymous@email} 
}

\maketitle

% 오타 검수
% 단위 앞에 띄어쓰기
% 약어 나오는 타이밍
% ref 제목 통일, iso4 약어로 수정, 페이지 통일
% fig, table 제목 수정

\begin{abstract} % 20줄
Speech-production variability in patients with speech impairments can cause the produced utterance to deviate from the speaker's intended message. For electroencephalogram (EEG)-based intention decoding, such variability may introduce articulation-dependent patterns into learned representations, leading to inconsistent performance between correctly articulated and misarticulated speech. To address this problem, we recorded EEG data from speech-impaired patients during a speech task containing both articulation conditions and developed a learning framework that combines multitask learning, dual attention, and distribution alignment to reduce articulation-related bias. The proposed method reduced the correct--misarticulated macro-F1 gap from 7.05 to 1.99 percentage points while maintaining competitive overall decoding performance. Frequency-specific analysis further showed significant reductions in articulation-related spectral bias across frequency bands. These findings suggest that reducing articulation-dependent variability can stabilize EEG-based intention decoding when speech production does not reliably reflect the intended message, providing preliminary evidence toward more reliable assistive communication.
\end{abstract}


\section{INTRODUCTION} %%%%%%%%%%%%%%%%%%%%%%%%%%%%%%%%%%%%%%%%%%%%%%%%%%%%%%%%%%%%%%%%%%%%%%%%%%%%%%%%%%
\label{sec:intro}

Speech impairments can distort intended messages through articulation or phonological errors. This intention--production mismatch hinders communication \cite{Damasio1992,Enderby2013}. Prior brain-network studies instead focus on neurological diagnosis \cite{yu2019weighted,zhao2020diagnosis}. This highlights the need for intention recovery.

Audio-based recognition relies on produced speech, which may differ from intended messages \cite{Le2016,Green2021,Sanguedolce2024}. Speech synthesis and recognition focus on acoustic output \cite{kim2021fregan,lee2022hierspeech,intro-asr2}. Acoustic representation-based voice conversion methods share this focus \cite{choi2023diffhiervc,choi2024dddmvc}. In contrast, electroencephalography (EEG) provides complementary information for intention decoding \cite{LopezBernal2022,lee2021decoding,Dekker2023}. EEG-based voice reconstruction and decoding further explore this potential \cite{lee2023voicereconstruction,Fan2025}. Related work spans speech generation, brain--computer interface (BCI) evaluation, and EEG representations \cite{lee2025hierspeechpp,jeong2022competition,rel-eegconformer}. EEG imagery and gesture recognition extend human--machine interaction \cite{ahn2023multiscale,lee2006gesture}.

However, speech-production variability can make identical intentions yield articulation-dependent EEG patterns rather than stable intention features. This resembles shortcut learning and group shift \cite{Geirhos2020,Sagawa2020}. Such variability motivates consistent intention decoding.

We investigate EEG-based intention decoding across correct and misarticulated speech in patients. We use multitask learning, dual-attention modulation, and distribution alignment to reduce articulation bias while preserving discriminative features. We assess performance, articulation gaps, representations, and spectral bias under variable production.

\section{METHODS} %%%%%%%%%%%%%%%%%%%%%%%%%%%%%%%%%%%%%%%%%%%%%%%%%%%%%%%%%%%%%%%%%%%%%%%%%%%%%%%%%%

\subsection{Experimental Procedure}

\subsubsection{Participants} Two adults with chronic speech impairments participated. S1 was a 50-year-old man with mild-to-moderate dysarthria (speech intelligibility: 61--80 \%), while S2 was a 54-year-old woman with aphasia and mild cognitive impairment (speech intelligibility: 21--30 \%). Both completed the experimental procedures as instructed and provided written informed consent under Korea University IRB approval (KUIRB-2025-0547-01).

\subsubsection{Experimental Paradigm}
We collected 900 trials across six separate-day sessions. Three raters labeled target-matched speech as correct and other responses (including silence) as misarticulated, by majority vote. The automatic speech task (AST) used familiar Korean sequences \textit{``wol-hwa-su-mok-geum''}, \textit{``a-e-i-o-u''}, and \textit{``ga-na-da-ra-ma''} \cite{hana-winter}. Session durations accommodated fatigue (Table~\ref{tab:accuracy_stats}).

%=========================================================================

\begin{table*}[t]
\centering
\caption{Comparison of automatic speech recognition (ASR) and EEG-based decoding methods (mean $\pm$ standard deviation across sessions). Condition-wise macro-F1 is averaged across sessions and expressed as a percentage. MTL=multitask learning; MMD=maximum mean discrepancy; Cor.=correct; Mis.=misarticulated; Gap=absolute difference between condition-wise macro-F1 means (\%p).}
\label{tab:comparison_full}
\setlength{\tabcolsep}{10pt}
\renewcommand{\arraystretch}{0.9}
\small
\begin{tabular}{lcccc>{\columncolor{gray!15}}cccc}
\toprule
& \multicolumn{2}{c}{\textbf{Overall}} & \multicolumn{3}{c}{\textbf{Condition Macro-F1}} & \multicolumn{3}{c}{\textbf{Class-wise}} \\
\cmidrule(lr){2-3}\cmidrule(lr){4-6}\cmidrule(lr){7-9}
\textbf{Model} & \textbf{Acc (\%)} & \textbf{Macro-F1} & \textbf{Cor.} & \textbf{Mis.} & \textbf{Gap ($\downarrow$)} & /geum/ & /u/ & /ma/ \\
\midrule
\multicolumn{9}{l}{\textit{Acoustic ASR (mapped)}} \\
\quad Qwen3-ASR-0.6B \cite{intro-asr2} & 41.56 $\pm$ 16.58 & 0.38 $\pm$ 0.13 & 42.55 & 17.10 & 25.45 & \textbf{53.67} & 26.67 & 44.33 \\
\midrule
\multicolumn{9}{l}{\textit{EEG-based Models}} \\
\quad DeepConvNet \cite{rel-deepconvnet} & 32.10 $\pm$ 5.45 & 0.25 $\pm$ 0.06 & 20.17 & 36.55 & 16.38 & 6.84 & \textbf{63.55} & 36.65 \\
\quad ShallowConvNet \cite{rel-deepconvnet} & 47.05 $\pm$ 12.65 & 0.44 $\pm$ 0.14 & 42.51 & 38.11 & 4.40 & 41.20 & 36.68 & \textbf{62.46} \\
\quad EEGNet \cite{rel-eegnet} & 46.77 $\pm$ 7.46 & 0.44 $\pm$ 0.08 & 41.79 & 35.70 & 6.09 & 47.54 & 37.69 & 51.02 \\
\quad EEGConformer \cite{rel-eegconformer} & 48.11 $\pm$ 2.41 & 0.44 $\pm$ 0.03 & 41.71 & 32.87 & 8.84 & 51.16 & 36.40 & 49.95 \\
\quad CTNet \cite{rel-ctnet} & 44.07 $\pm$ 6.96 & 0.41 $\pm$ 0.05 & 41.03 & 31.27 & 9.76 & 41.56 & 44.99 & 47.36 \\
\midrule
\quad Simple MTL & 45.83 $\pm$ 9.32 & 0.43 $\pm$ 0.09 & 37.35 & 44.40 & 7.05 & 40.59 & 45.30 & 59.39 \\
\quad + Dual-attention & 49.13 $\pm$ 5.62 & 0.48 $\pm$ 0.06 & 46.23 & 39.04 & 7.19 & 47.62 & 43.29 & 57.05 \\
\quad + MMD (Ours) & \textbf{52.00 $\pm$ 7.49} & \textbf{0.50 $\pm$ 0.09} & \textbf{47.54} & \textbf{45.54} & \textbf{1.99} & 47.11 & 48.79 & 58.25 \\
\bottomrule
\end{tabular}
\end{table*}

%=========================================================================

\subsection{EEG Acquisition and Feature Representation}

32-channel EEG was sampled at 500 Hz and band-pass filtered to 1--50 Hz. Independent component analysis (ICA) with ICLabel excluded muscle artifacts (probability $\geq 0.80$) \cite{method-ica,method-icalabel}. We extracted the 3 s speech interval per trial.

% \cite{method-icalabel}

Power spectral density (PSD) was computed per trial and channel using Welch's method on the 3 s speech interval over 1--50 Hz, at 1 Hz resolution. %Although PSD removes temporal dynamics, it enables stable learning from limited patient data and aligns with the frequency-based bias analysis. PSD features are computationally efficient to compute \cite{method-psd2}.

% PSD provides a compact frequency-domain representation by summarizing high-dimensional time-series EEG signals into band-wise power features, facilitating stable learning from limited data. 

%=========================================================================

\begin{table}[t]
\centering
\caption{Session-wise speech-production outcomes (\%).}
\label{tab:accuracy_stats}
\setlength{\tabcolsep}{4.5pt}
\renewcommand{\arraystretch}{0.85}
\small
\begin{tabular}{ccccc}
\toprule
& \multicolumn{2}{c}{\textbf{S1}} &
\multicolumn{2}{c}{\textbf{S2}} \\
\cmidrule(lr){2-3}
\cmidrule(lr){4-5}
\textbf{Session} &
\textbf{Correct} &
\textbf{Misarticulated} &
\textbf{Correct} &
\textbf{Misarticulated} \\
\midrule
1 & 65.33 & 34.67 & 79.33 & 20.67 \\
2 & 65.33 & 34.67 & 72.67 & 27.33 \\
3 & 76.67 & 23.33 & -- & -- \\
4 & 67.33 & 32.67 & -- & -- \\
\midrule
\textit{Avg.} &
\textit{68.67} & \textit{31.33} &
\textit{76.00} & \textit{24.00} \\
\bottomrule
\end{tabular}
\end{table}

%=========================================================================

\subsection{Model Architecture}

\subsubsection{Articulation-Aware Multitask Learning}
Each trial is represented as a $32 \times 50$ channel--frequency PSD matrix and encoded into a 64-dimensional latent representation $\mathbf{z}$ using two fully connected layers ($1,600 \rightarrow 256 \rightarrow 64$) with batch normalization and dropout (0.3). The primary class branch predicts one of three intended speech classes, while the auxiliary articulation-condition branch distinguishes correct and misarticulated trials~\cite{method-multitask}. Their losses are combined as
\begin{equation}
\mathcal{L}_{\mathrm{MTL}}
=
\mathcal{L}_{\mathrm{cls}}
+
\lambda_{\mathrm{dom}}\mathcal{L}_{\mathrm{dom}},
\end{equation}
where $\lambda_{\mathrm{dom}}$ weights articulation-condition supervision.

\subsubsection{Dual-Attention Modulation}
Class and articulation-condition responses $f_c(\cdot)$ and $f_d(\cdot)$ ($64 \rightarrow 32 \rightarrow 64$) modulate features while preserving intention-relevant information:
\begin{equation}
\tilde{\mathbf{z}}
=
\mathbf{z}
\odot
\sigma
\left(
f_c(\mathbf{z})-\gamma f_d(\mathbf{z})
\right),
\end{equation}
Here $\gamma$ is a learned articulation-response weight, $\sigma(\cdot)$ the sigmoid, and $\odot$ element-wise multiplication.

\subsubsection{MMD-Based Distribution Alignment}
To further reduce the discrepancy between correct and misarticulated representations, we apply maximum mean discrepancy (MMD) \cite{method-mmd}.
\begin{equation}
\mathcal{L}_{\mathrm{MMD}}
=
\left\|
\frac{1}{N_c}
\sum_{i=1}^{N_c}
\phi(\tilde{\mathbf{z}}_i^c)
-
\frac{1}{N_m}
\sum_{j=1}^{N_m}
\phi(\tilde{\mathbf{z}}_j^m)
\right\|_{\mathcal{H}}^2,
\end{equation}
where $\phi(\cdot)$ is the radial basis function (RBF)-kernel mapping. The final objective is
\begin{equation}
\mathcal{L}
=
\mathcal{L}_{\mathrm{cls}}
+
\lambda_{\mathrm{dom}}\mathcal{L}_{\mathrm{dom}}
+
\lambda_{\mathrm{MMD}}\mathcal{L}_{\mathrm{MMD}}.
\end{equation}

\begin{table}[t]
\centering
\caption{Illustrative intention-decoding examples. Acoustic Output denotes the observed speech output, and ASR (mapped) denotes its nearest predefined target class. Green=correct prediction, Red=incorrect prediction.}
\label{tab:qualitative_examples}
\setlength{\tabcolsep}{7pt}
\renewcommand{\arraystretch}{1.05}
\small
\begin{tabular}{lcccc}
\toprule
\textbf{Condition} & \textbf{Target} & \makecell{\textbf{Acoustic}\\\textbf{Output}} & \makecell{\textbf{ASR}\\\textbf{(mapped)}} & \makecell{\textbf{EEG}\\\textbf{(Ours)}} \\
\midrule
Correct & /ma/ & \cellcolor{green!15}/ma/ & \cellcolor{green!15}/ma/ & \cellcolor{green!15}/ma/ \\
\midrule
Misarticulated & /ma/ & \cellcolor{red!15}/ba/ & \cellcolor{green!15}/ma/ & \cellcolor{green!15}/ma/ \\
& /u/ & \cellcolor{red!15}/mu/ & \cellcolor{red!15}/geum/ & \cellcolor{green!15}/u/ \\
\midrule
Ambiguous & /u/ & \cellcolor{red!15}/um/ & \cellcolor{red!15}/geum/ & \cellcolor{green!15}/u/ \\
& /geum/ & \cellcolor{red!15}/ng/ & \cellcolor{red!15}/u/ & \cellcolor{green!15}/geum/ \\
\midrule
Silent & /ma/ & \cellcolor{red!15}-- & \cellcolor{red!15}/geum/ & \cellcolor{green!15}/ma/ \\
\bottomrule
\end{tabular}

\vspace{2pt}
{\raggedright \textit{Note:} In this study, all non-correct trials were treated as belonging to the misarticulated condition.\par}
\end{table}

%=========================================================================

\begin{figure*}[t]
  \centering
  \includegraphics[width=0.9\linewidth]{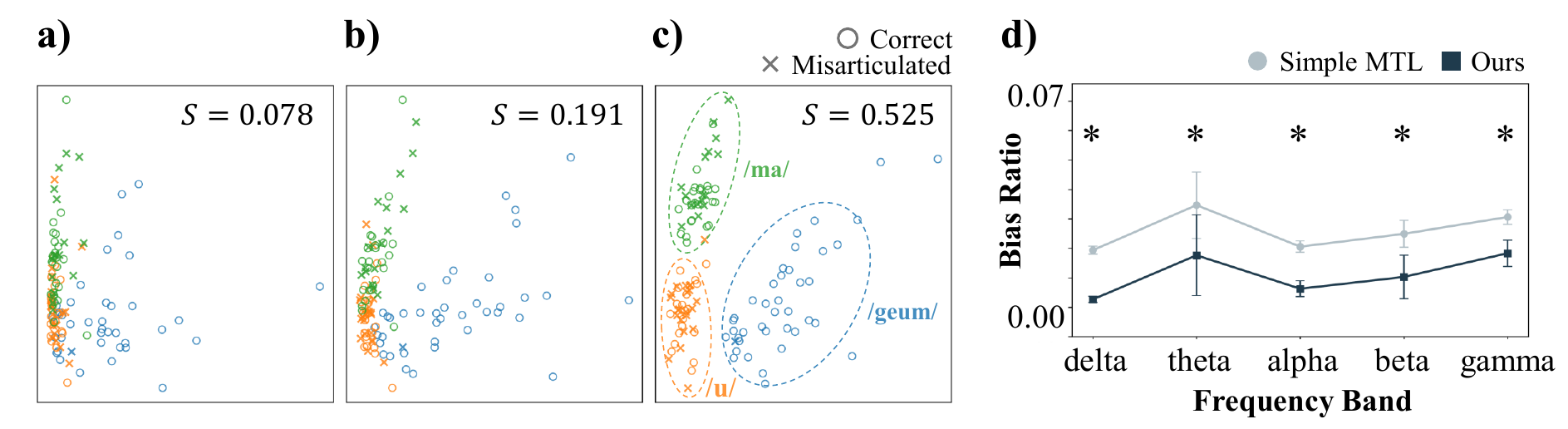}
        % \caption{Representation stability and articulation-related bias analysis. (a–c) PCA visualization of learned embeddings at early, middle, and final training stages. $S$=silhouette score. (d) Bias ratio comparison between Simple MTL and Ours (* $p < 0.05$, Wilcoxon signed-rank test). MTL=multitask learning.}
        \caption{Representation stability and articulation-related bias analysis.
        (a--c) Principal component analysis (PCA) of embeddings at early, middle, and final training stages. $S$=silhouette score.
        (d) Bias ratio comparison between Simple MTL and Ours. Error bars show subject/session-level standard deviation ($n=6$). Asterisks indicate significant paired differences between Simple MTL and Ours (Wilcoxon signed-rank test, Benjamini--Hochberg corrected, $q<0.05$). MTL=multitask learning.}
  \label{fig:representation}
\end{figure*}

\subsection{Frequency-specific Bias Analysis}

To assess spectral bias, we compared gradient-based band importance of Simple MTL and our model \cite{band-importance}. For PSD input $\mathbf{X} \in \mathbb{R}^{32 \times 50}$, trial-$i$ importance of band $b$ is
\begin{equation}
\mathcal{I}_{i,b}=
\frac{1}{C|F_b|}
\sum_{c=1}^{C}\sum_{f\in F_b}
\left|
\frac{\partial s_i}{\partial X_{i,c,f}}
\right|,
\end{equation}
Here $s_i$ is the predicted-class logit, $C$ the channel count, and $F_b$ the bins in band $b$.

Averaging importance separately across correct and misarticulated trials gives bias ratio
\begin{equation}
B_b=
\frac{\left|\mathcal{I}_{b,\mathrm{mis}}-\mathcal{I}_{b,\mathrm{cor}}\right|}
{\mathcal{I}_{b,\mathrm{mis}}+\mathcal{I}_{b,\mathrm{cor}}}.
\end{equation}
Lower $B_b$ indicates less articulation-related difference in band importance.

%=========================================================================

\begin{table}[t]
\centering
\caption{Ablation study on the alignment loss weights. Cor=correct, Mis=misarticulated; Condition scores are macro-F1 (\%); Gap=absolute difference (\%p).}
\label{tab:alignment_ablation}
\setlength{\tabcolsep}{5pt}
\renewcommand{\arraystretch}{0.9}
\small
\begin{tabular}{cccccc}
\toprule
\textbf{$\lambda_{\text{dom}}$} & \textbf{$\lambda_{\text{MMD}}$}
& \textbf{Acc (\%)}
& \textbf{Macro-F1}
& \makecell{\textbf{Cor. / Mis.}\\Macro-F1} 
& \textbf{Gap (↓)} \\
\midrule
0.1 & 0.0 & 49.13 & 0.48 & 46.23 / 39.04 & 7.19 \\
0.1 & 0.1 & 48.76 & 0.46 & 44.80 / 39.93 & 4.87 \\
\rowcolor{gray!15}
0.1 & 0.2 & \textbf{52.00} & \textbf{0.50} & \textbf{47.54 / 45.54} & \textbf{1.99} \\
0.1 & 0.3 & 49.35 & 0.47 & 46.17 / 40.54 & 5.63 \\
\bottomrule
\end{tabular}
\end{table}

%=========================================================================

\subsection{Training Details}

All EEG models used within-session 3-fold cross-validation; each training fold included training/validation subsets for model selection and early stopping. Batch size was 8. For MMD alignment, majority-condition features were randomly partitioned into minority-size subsets. We used $\lambda_{\mathrm{dom}}=0.1$, $\lambda_{\mathrm{MMD}}=0.2$, RBF $\sigma=5.0$, and Adam (up to 350 epochs, learning rate $1\times10^{-4}$, encoder dropout 0.3, early-stopping patience 50).

All EEG baselines shared PSD inputs and cross-validation; experiments used seed 56 on an NVIDIA RTX 3090. Qwen3-ASR-0.6B required no task-specific fine-tuning; phoneme-level similarity mapped outputs to three targets.

\section{RESULTS AND DISCUSSION} %%%%%%%%%%%%%%%%%%%%%%%%%%%%%%%%%%%%%%%%%%%%%%%%%%%%%%%%%%%%%%%%%%%%%%%%%%%%%%%%%%

\subsection{Baseline Performance Comparison}

Table~\ref{tab:comparison_full} and Table~\ref{tab:qualitative_examples} present a comparison between ASR-based inference and EEG-based decoding methods. While ASR outputs were mapped to predefined classes based on phoneme-level distance, acoustic-only inference achieved 41.56\% accuracy with a condition-wise macro-F1 gap of 25.45 percentage points.

Furthermore, EEG-based baselines exhibited substantial correct--misarticulated macro-F1 gaps, reaching up to 16.38 percentage points. This suggests articulation-related bias, where models rely on articulation-specific patterns rather than stable intention-related features.

In contrast, the proposed method reduced the correct--misarticulated macro-F1 gap to 1.99 percentage points while maintaining competitive overall accuracy and macro-F1.

% This suggests that the improvement was achieved without sacrificing overall discriminative performance, but by promoting more stable decoding across articulation conditions. 

\subsection{Representation Analysis}

To examine representation stability during training, we visualized the learned embeddings using PCA at different stages. The silhouette score measures cluster compactness and separation, with higher values indicating better-defined clusters \cite{silhouettes}. As shown in Fig.~\ref{fig:representation}(a--c), the silhouette score increases ($S = 0.078 \rightarrow 0.525$), indicating more compact and separated class clusters. Misarticulated trials also increasingly align with their intended speech classes rather than forming articulation-dependent groupings. These results suggest that articulation-aware learning can stabilize EEG-based speech decoding across articulation conditions.

\subsection{Effect of Training Strategy}

To examine how bias reduction manifests across spectral components, we conducted band-wise bias ratio analysis (Fig.~\ref{fig:representation}(d)). The MTL baseline showed articulation-related bias across multiple frequency bands, whereas the proposed method consistently reduced this bias, with statistically significant improvements ($q<0.05$). Given the within-patient dependence among sessions, these findings provide exploratory evidence that articulation-aware learning reduces articulation-related bias while preserving intention-relevant representations.

\subsection{Ablation Study}

Simple MTL alone did not sufficiently reduce articulation bias; dual-attention improved accuracy, and MMD narrowed the correct--misarticulated gap (Table~\ref{tab:comparison_full}). Varying alignment weights (Table~\ref{tab:alignment_ablation}) showed that $\lambda_{\text{dom}}=0.1$ and $\lambda_{\text{MMD}}=0.2$ best balanced accuracy and gap reduction. Stronger alignment degraded performance, potentially suppressing intention-relevant features. These results indicate complementary benefits from feature modulation and distribution alignment.

\section{CONCLUSION} %%%%%%%%%%%%%%%%%%%%%%%%%%%%%%%%%%%%%%%%%%%%%%%%%%%%%%%%%%%%%%%%%%%%%%%%%%%%%%%%%%

We investigated EEG-based decoding of intended speech under speech-production variability in speech-impaired patients. We applied articulation-aware learning to preserve intention-relevant representations while reducing articulation-related variability. The proposed method improved decoding performance and reduced the correct--misarticulated performance gap. Representation and spectral analyses further indicated more stable EEG patterns across articulation conditions. Future studies should validate these findings in larger patient cohorts and further examine the influence of residual speech-related muscle activity. Future integration with emotion-controllable speech synthesis could support more expressive assistive communication \cite{cho2024emosphere,cho2025emospherepp}.

% \section*{References}
\bibliographystyle{jabbrv_IEEEtran}
\bibliography{ref}

\end{document}